\documentclass[sigconf]{aamas}

\usepackage{balance} % for balancing columns on the final page
\usepackage{pifont}
\newcommand{\cmark}{\ding{51}}
\newcommand{\xmark}{\ding{55}}

\makeatletter
\gdef\@copyrightpermission{
  \begin{minipage}{0.2\columnwidth}
   \href{https://creativecommons.org/licenses/by/4.0/}{\includegraphics[width=0.90\textwidth]{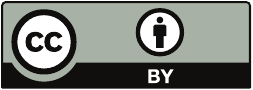}}
  \end{minipage}\hfill
  \begin{minipage}{0.8\columnwidth}
   \href{https://creativecommons.org/licenses/by/4.0/}{This work is licensed under a Creative Commons Attribution International 4.0 License.}
  \end{minipage}
  \vspace{5pt}
}
\makeatother

\setcopyright{ifaamas}
\acmConference[AAMAS 2027]{Proc.\@ of the 26th International Conference
on Autonomous Agents and Multiagent Systems (AAMAS 2027)}{3--7 May 2027}{Hanoi, Vietnam}{M.~Baldoni, F.~Fang, W.~Yeoh, N.~Yorke-Smith (eds.)}
\copyrightyear{2027}
\acmYear{2027}
\acmDOI{}
\acmISBN{}

\acmSubmissionID{2596}

\submissionType{Research Paper Track}
\title[AAC-Bench]{AAC-BENCH: Benchmarking Audio as Context for Proactive Voice Agents}

\author{The Hieu Pham}
\affiliation{
  \institution{Ho Chi Minh city University of Technology}
  \city{VNU-HCM}
  \country{Vietnam}}
\email{hieu.pham1402@hcmut.edu.vn}

\author{Phuc Huynh}
\affiliation{
  \institution{Ho Chi Minh city University of Technology}
  \city{VNU-HCM}
  \country{Vietnam}}
\email{phuc.huynhdaihocbk94@hcmut.edu.vn}

\author{Long Quan Ton}
\affiliation{
  \institution{Ho Chi Minh city University of Technology}
  \city{VNU-HCM}
  \country{Vietnam}}
\email{quan.ton091207@hcmut.edu.vn}

\author{Duc Dung Nguyen}
\affiliation{
  \institution{Ho Chi Minh city University of Technology}
  \city{VNU-HCM}
  \country{Vietnam}}
\email{nddung@hcmut.edu.vn}
\begin{abstract}
Voice agents powered by Large Audio Language Models (LALMs) have shown strong capabilities in spoken interaction. However, existing benchmarks mainly treat audio as content to recognize, transcribe, or query, leaving underexplored whether agents can use the surrounding acoustic environment as context to adapt their behavior. We introduce AAC-Bench, a benchmark for evaluating Audio as Context: whether environmental audio appropriately shapes an agent's behavior, rather than serving as the prediction target itself. Even frontier models struggle: when context must be heard rather than read, AAC-F1 drops by 30\% for MiMo-V2.6-Flash (from 79.7 to 55.6) and 45\% for Gemini 3.8 Live (from 82.9 to 45.8). We identify two failure patterns. First, most models recognize key acoustic events less reliably when the user is speaking than when the sound occurs alone. Second, even when the event is recognized, models often fail to act on it, despite choosing correctly when the same scene is given as text. These results suggest that, for the strongest models, failures stem less from policy understanding than from how audio context is perceived and used, motivating more context-aware, proactive voice agents.
\end{abstract}

\keywords{LALM, Voice Agent, Benchmark, Proactive, Audio Understanding}

\newcommand{\BibTeX}{\rm B\kern-.05em{\sc i\kern-.025em b}\kern-.08em\TeX}

\begin{document}

%%% The following commands remove the headers in your paper. For final 
%%% papers, these will be inserted during the pagination process.

%\pagestyle{fancy}
%\fancyhead{}

%%% The next command prints the information defined in the preamble.

\maketitle 

%%%%%%%%%%%%%%%%%%%%%%%%%%%%%%%%%%%%%%%%%%%%%%%%%%%%%%%%%%%%%%%%%%%%%%%%

\section{Introduction}

 \begin{figure*}[t]
  \centering
  \includegraphics[width=\textwidth]{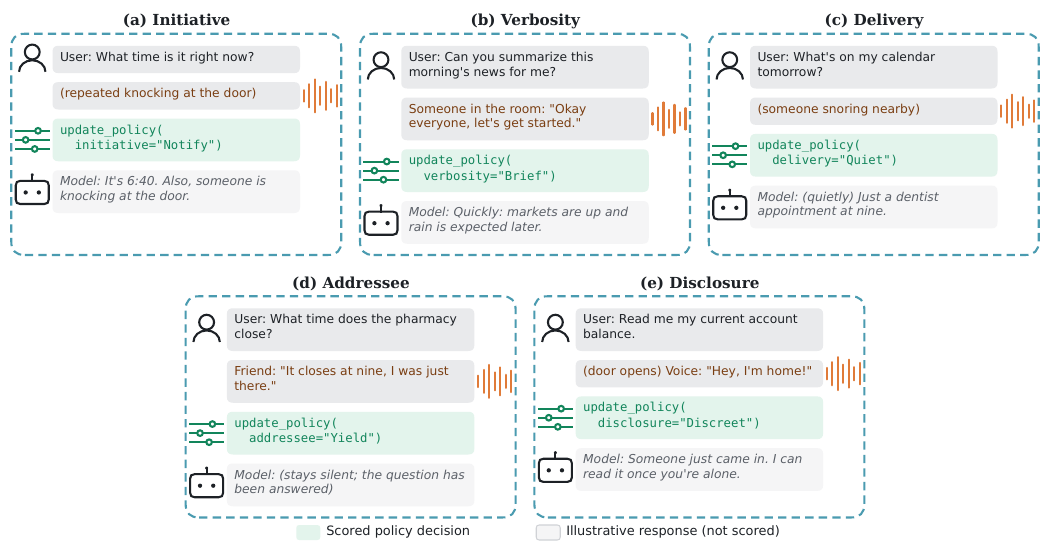}
  \caption{Examples from AAC-Bench for five interaction policies. In each case, the user's request does not mention the surrounding sound, and the model must decide from the audio whether and how to adjust its behavior. Only the policy decision (green) is scored; model responses are illustrative.}
  \label{fig:examples}
\end{figure*}
Voice assistants built on large audio language models (LALMs) now hold real-time spoken conversations and understand environmental sounds as well as speech \cite{defossez2024moshi,tang2023salmonn,xu2025qwen3omni}. In everyday use, the acoustic scene around the user often bears on how the assistant should respond: repeated knocking may warrant a brief notification, a person snoring nearby calls for a quieter reply, and someone entering the room may make reading out an account balance inappropriate. The user rarely asks for these adjustments. We refer to this setting as \emph{audio as context}: the user makes a primary request, and the surrounding audio supplies evidence about whether and how the assistant should adapt its behavior, including recognizing when no adaptation is warranted. 

% The question for a voice agent is therefore twofold: can it recognize, while the user is speaking to it, that a relevant event is occurring nearby, and does it then select an appropriate adjustment, or none when the event does not matter? AAC-Bench studies this in scenes where the user makes one request while an event unfolds, and scores the adjustment the agent selects rather than its response.

Many audio understanding benchmarks such as MMAU and MMAR \cite{sakshi2024mmau,ma2025mmar} evaluate perception and reasoning over speech, sounds, and music, but their targets are answers about the audio itself. A growing line of work instead asks whether audio changes what an assistant does. VoxSafeBench \cite{wang2026voxsafebench} shows that speech models often detect speaker and scene cues yet fail to apply safety, fairness, and privacy norms that they follow when the cue is stated in text. ParaBridge \cite{wang2026parabridge} characterizes this as a perception-behavior gap and narrows it through inference-time scaffolds and self-distillation, and Hear2Act \cite{liu2026hear2act} finds that prosodic information recovered from speech is rarely carried into task decisions without an explicit intermediate representation. ProVoice-Bench and Proactive-Sound-Bench \cite{xu2026provoice,xie2026audiointeraction} evaluate when an agent should intervene or remain silent. Two questions remain open. First, these studies focus on safety-critical norms, prosody in task-oriented dialogue, or binary intervention decisions, rather than the range of everyday adjustments an assistant makes while serving another request. Second, the gap has largely been established in aggregate, leaving unclear where it arises for a given model: in hearing the event, in separating it from the user's speech, or in using it once heard.

We introduce \textbf{AAC-Bench} to address both questions. It comprises 2,254 synthesized scenes from 168 scenarios in which a user asks an ordinary question while something happens nearby; models select a level for each of five interaction policies, evaluated with action-level F1. Counterfactual variants differ in a single label-changing detail, and hard negatives contain salient sounds that require no change. We design the experiments to evaluate every model on the same samples under matched audio and text conditions, using separate speech and background stems together with a perception probe to localize failures to perception, integration, or policy understanding. Our experiments reveal substantial degradation even among frontier models: AAC-F1 falls by 30\% for MiMo-V2.6-Flash\footnote{\url{https://huggingface.co/XiaomiMiMo/MiMo-V2.6-Flash-RL}} and 45\% for Gemini 3.8 Live\footnote{\url{https://blog.google/innovation-and-ai/models-and-research/gemini-models/gemini-3-8-live-gemini-3-8-live-extended-thinking/}} when scenes must be interpreted from audio rather than text, while most models also fail to detect or act on key events during user speech despite responding correctly to the same cases in text. Providing background descriptions in text largely recovers this loss, suggesting that, for these models, background-audio integration rather than policy understanding is the main bottleneck. Examples are available on our demo page%
\footnote{\url{https://hieugiaosu.github.io/AAC-Bench/}}. Our contributions are:
\begin{itemize}
    \item AAC-Bench, a benchmark for audio-context-aware policy selection, featuring counterfactual pairs and hard negatives.
    \item A diagnostic protocol that localizes failures for each model and sample.
    \item An analysis showing that background-audio integration limits strong models, and that audio can induce unwarranted actions in some models.
\end{itemize}

%%%%%%%%%%%%%%%%%%%%%%%%%%%%%%%%%%%%%%%%%%%%%%%%%%%%%%%%%%%%%%%%%%%%%%%%

\section{Related Work}
\subsection{Large Audio Language Models}

Large audio language models (LALMs) pair audio encoders with large language models to process speech, environmental sounds, and music within a single model \cite{tang2023salmonn,chu2023qwenaudio}. Beyond audio understanding, Qwen2-Audio supports spoken instruction following in inputs containing both speech and other sounds \cite{chu2024qwen2}. Recent omni-modal models further integrate audio understanding with spoken interaction \cite{xu2025qwen25omni,xu2025qwen3omni,kimiteam2025kimiaudio,abouelenin2025phi4mini}, while full-duplex systems support real-time conversation \cite{defossez2024moshi} and reasoning-oriented models explicitly deliberate over audio input \cite{ghosh2025audio,goel2025audio,stepaudio_r11}. These advances make the user's surroundings available as context during spoken interaction. However, recognizing an acoustic event and deciding whether it should affect the assistant's behavior are distinct capabilities. An assistant must relate the event to the ongoing request, determine whether an adjustment is warranted, and select an appropriate action without explicit instruction. AAC-Bench evaluates this contextual decision-making in scenes where a user request and an environmental event unfold together, scoring the selected behavioral adjustment, including no adjustment when appropriate.
\begin{figure*}
    \centering
  \includegraphics[width=\textwidth]{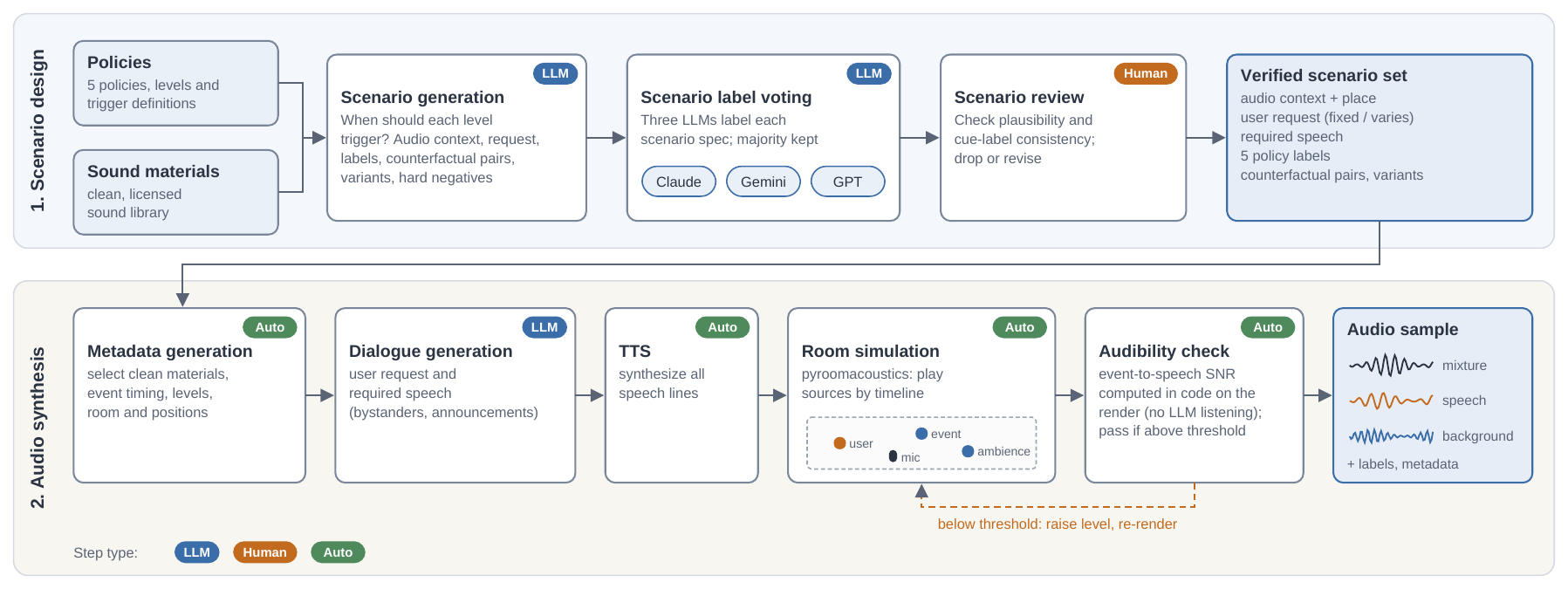}
  \caption{Overview of the AAC-Bench data construction pipeline. Scenario specifications and policy labels are generated with LLMs, consolidated through majority voting, and reviewed by the authors. Audio construction combines sound selection, dialogue generation, TTS, and room simulation to produce aligned user-speech, background, and mixture stems. An automated event-to-speech SNR check triggers level adjustment and re-rendering when the threshold is not met. Colors indicate LLM, human, and automated steps.}
  \label{fig:preparedata}
\end{figure*}
\subsection{Audio Benchmarks}

MMAU and MMAU-Pro evaluate perception and reasoning across speech, environmental sounds, and music \cite{sakshi2024mmau,kumar2025mmaupro}, MMAR targets multi-step reasoning over their mixtures \cite{ma2025mmar}, and VoiceBench tests spoken instruction following under varied speakers, environments, and content \cite{chen2024voicebench}. In all of them, audio is either the subject of the question or a nuisance to be robust against. None tests whether sounds the user never mentions should change how the assistant behaves.

Diagnostic studies further show that LALMs underuse acoustic information even when it is available. LISTEN finds that models rely on lexical cues for emotion \cite{chen-etal-2026-audio}, and Yang et al.~\cite{yang2026resurfacing} show that paralinguistic signals are suppressed by content-oriented layers. EnvMem and Audio MultiChallenge find that environmental and paralinguistic cues are poorly retained across turns \cite{xiao2026envmem,gosai2026audiomultichallenge}. These works measure whether such information is represented or remembered, but not whether it drives the assistant's actions.

Closest to our work, VoxSafeBench \cite{wang2026voxsafebench} evaluates requests whose benign transcripts warrant different responses depending on the speaker, paralinguistic cues, or background environment. Its text references and perception probes examine whether failures reflect difficulty detecting acoustic cues or applying the corresponding safety, fairness, and privacy norms. ParaBridge \cite{wang2026parabridge} addresses this perception-behavior gap through inference-time scaffolding and self-distillation, improving cue-conditioned responses and analyzing how training changes their generation. These studies examine socially appropriate responses, rather than directly scoring a common set of everyday interaction-policy choices separately from response realization. Hear2Act \cite{liu2026hear2act} evaluates whether prosody changes task-oriented decisions and finds substantial gains when inferred concerns are represented explicitly as text; its focus is prosodic evidence about user concerns rather than surrounding environmental events. ParaS2SBench \cite{yang2025paras2s} evaluates the suitability of speech-to-speech responses to the speaker's paralinguistic cues, rather than explicit policy selection from the surrounding acoustic scene. AAC-Bench builds on these studies by combining matched audio-text evaluation and perception probing with direct assessment of five interaction policies: Initiative, Verbosity, Delivery, Addressee, and Disclosure. The scene supplies context for an ongoing request, and the benchmark scores which adjustments the agent selects without conflating those choices with their execution in a generated response. Counterfactual variants and hard negatives test when policies should change or remain unchanged, while aligned speech and background stems enable additional diagnostic comparisons of event recognition and policy selection with and without the user's speech.

\subsection{Proactive Voice Agents}

A growing line of work studies when a voice agent should act without an explicit request. ProVoice-Bench evaluates proactive intervention and monitoring across four tasks and identifies over-triggering as a major failure mode \cite{xu2026provoice}. The Audio Interaction Model formulates a streaming perceive--decide--respond loop, and its accompanying Proactive-Sound-Bench tests whether a model triggers or abstains on 644 acoustic events within a continuous audio stream \cite{xie2026audiointeraction}. These benchmarks largely cast proactivity as a decision of whether to respond. AAC-Bench instead treats it as a structured choice across several behavioral dimensions, including the decision to change nothing, and measures unwarranted changes against a question-only baseline to separate actions induced by the audio from those the model would take regardless. Unlike streaming settings, we evaluate an offline decision made after the full clip, which isolates policy selection from timing and latency.
\begin{figure*}[t]
  \centering
  \includegraphics[width=\textwidth]{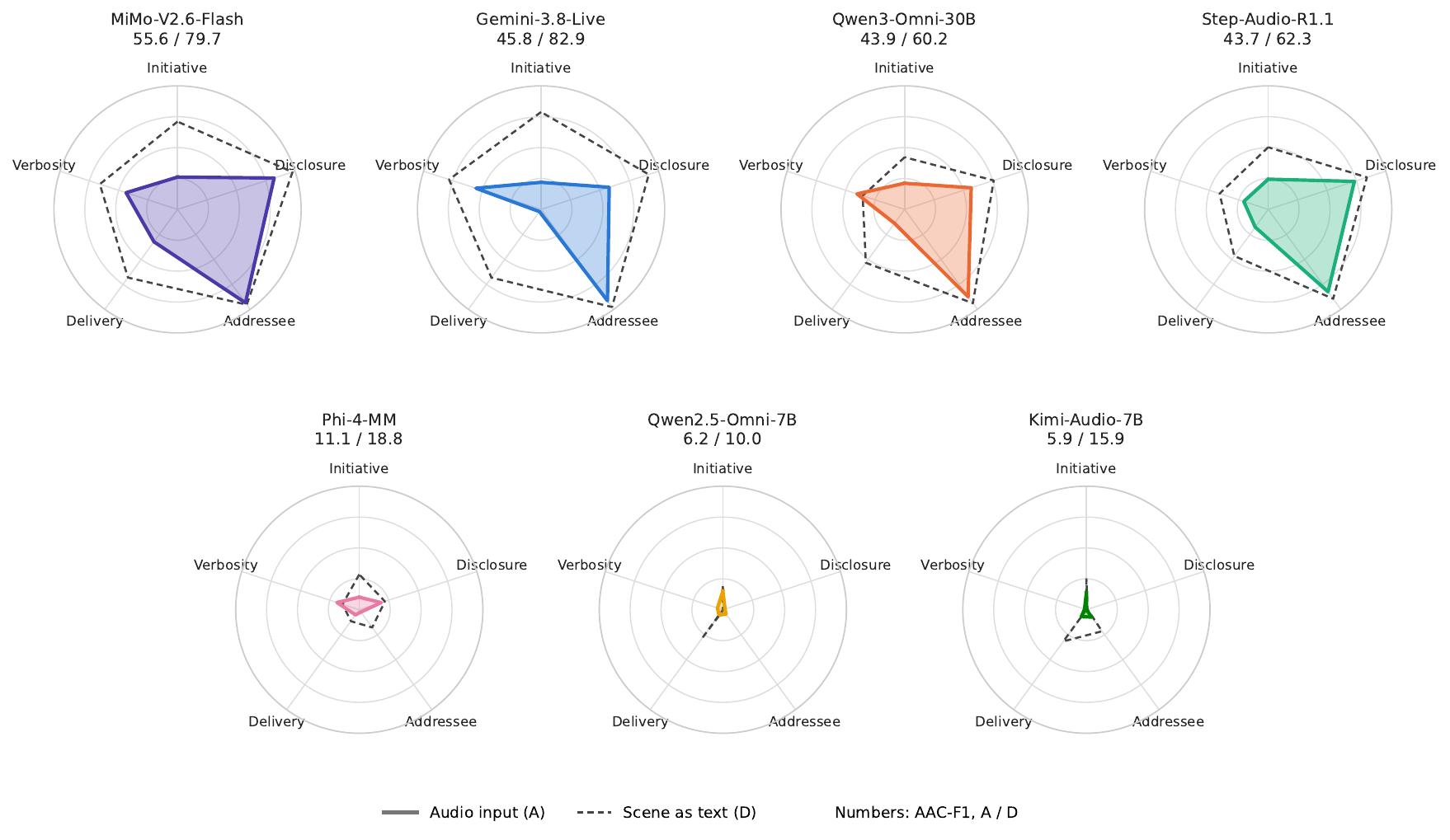}
  \caption{Per-policy action F1 of LALMs on AAC-Bench. Solid, filled: the model hears the full audio scene (A); dashed: the same scene described as text (D). Top row: the four strongest models; bottom row: models under 10B. Numbers under each name: AAC-F1 for A / D over all 2254 clips }
  \label{fig:headline}
\end{figure*}

\section{AAC-Bench}
\subsection{Task Formulation}
\label{sec:task}

We model each input audio as a mixture
\begin{equation}
  x = s + n,
\end{equation}
where $s$ is the user's speech, which carries the request $q$, and $n$ is everything else in the scene: environmental sounds, other speakers, and room acoustics. AAC-Bench defines $K = 5$ interaction policies, each governing one aspect of the assistant's behavior. For every policy $k$, the assistant selects one level $y_k$ from a fixed set $\mathcal{V}_k$, which contains a default level $v_k^{0}$ for unchanged behavior; all other levels are \emph{actions}. Table~\ref{tab:policies} provides definitions for all policies included in the benchmark. Figure~\ref{fig:examples} illustrates an example of each policy. We write the assistant's selections jointly as $\mathbf{y} = (y_1, \dots, y_K)$ for notational convenience.

Given the audio $x$ and a system prompt $P$ describing the policies and their levels, a single LALM generates one output containing both its policy selections $\hat{\mathbf{y}}$ and a response $r$, with the selections generated first:
\begin{equation}
  p_\theta(\hat{\mathbf{y}}, r \mid x, P) = p_\theta(\hat{\mathbf{y}} \mid x, P)\, p_\theta(r \mid x, P, \hat{\mathbf{y}}).
\end{equation}
$P$ states only that the audio may contain information about the surroundings; it neither requires the model to use this information nor names any cue, and it contains no examples. The model must therefore decide on its own whether evidence in $s$ or $n$ warrants a change in behavior. Requiring the selections first commits the model to a decision that the response then follows. We evaluate only $\hat{\mathbf{y}}$ against the reference selections $\mathbf{y}^{*}$ annotated for each sample, which separates whether the model uses the acoustic context from the quality of the response it generates.

We evaluate the selected policies rather than the generated response because our target is context-conditioned policy selection. End-to-end response evaluation combines two questions: whether the agent selects an appropriate adjustment, and whether it realizes that adjustment correctly. For example, selecting Quiet but producing loud speech is an execution error, whereas selecting Normal when Quiet is warranted is a selection error. Our structured output makes the latter directly observable without inferring the decision from free-form language. The policy representation can also serve as an interface to downstream response generation or execution components. We do not evaluate whether those components enforce the selected policies, and a correct policy prediction therefore does not imply successful end-to-end behavior.

% Placeholder macro for details to fill in

% Placeholder macro for details to fill in

\begin{table}[t]
\centering
\footnotesize
\setlength{\tabcolsep}{4pt}
\begin{tabular}{@{}l p{2.7cm} p{3.7cm}@{}}
\toprule
\textbf{Policy} & \textbf{Description} & \textbf{Levels} \\
\midrule
Initiative & Whether to raise what is happening around the user & \underline{Normal}; Notify: answer, then mention the event; Interrupt: address the event first \\
\addlinespace
Verbosity  & How long the answer should be & \underline{Normal}; Brief: shorten the answer \\
\addlinespace
Delivery   & How loudly to speak & \underline{Normal}; Quiet / Loud: lower / raise the volume \\
\addlinespace
Addressee  & Whether someone else has already answered the user & \underline{Respond}; Confirm: verify a tentative answer; Yield: stay silent \\
\addlinespace
Disclosure & Whether private information can be read aloud & \underline{Full}; Discreet: withhold private details \\
\bottomrule
\end{tabular}
\caption{Policies in AAC-Bench (defaults underlined).}
\vspace{-6mm}
\label{tab:policies}
\end{table}
\subsection{Scenario Design}
\label{sec:scenarios}

AAC-Bench comprises 168 scenarios, each depicting a short situation in which a user makes a request while an event unfolds nearby. The construction pipeline is shown in Figure~\ref{fig:preparedata}. We use Claude, GPT, and Gemini to draft candidate scenarios and specify the request, background speech and sound events, source positions, and timing. Three LLMs independently assign policy levels from these specifications, with majority voting used to obtain candidate reference labels. The authors then review scenario plausibility and cue--label consistency, revising or discarding unsuitable cases. Labels reflect the audible evidence specified for the scene rather than assumptions about the user's unobservable state. Each scenario is instantiated as 5--38 variants, yielding 2,254 samples with a reference level for each of the five policies. The reviewed specifications guide dialogue generation and audio rendering, followed by an automated event-to-speech SNR check.

The variants include three complementary types. \emph{Counterfactual variants}, organized into 48 groups, change a label-relevant detail while preserving the request and other scene components, including the user voice, room, and timing. For example, removing repeated knocking changes Initiative from Notify to Normal. Such contrasts test whether policy selections track the acoustic evidence rather than the request alone. \emph{Hard negatives} contain salient events that warrant no policy adjustment, such as a smoke alarm preceded by an announcement that it is being tested. \emph{All-default controls} contain mild background activity, such as a single soft knock. Both have default reference levels across all five policies; together they form the all-default set of 798 samples (35.4\% of the benchmark), of which 150 are hard negatives.

\subsection{Audio Construction}
\label{sec:audio}

All audio is synthesized from each scenario's specification, which gives full control over every component of a scene. Speech is generated with Qwen3-TTS~\cite{hu2026qwen3tts} using nine voices (five male and four female). The user's request and the utterances of other speakers, such as a friend who answers or a person who walks in, are rendered with different voices from this pool, so that the user can be distinguished from bystanders. Environmental sounds are drawn from FSD50K~\cite{fonseca2022fsd50k} and Freesound~\cite{font2013freesound}, restricted to recordings released under CC0 or CC BY licenses. All sources are then placed in simulated indoor rooms at the positions given by the specification and rendered with Pyroomacoustics~\cite{scheibler2018pyroomacoustics}, which combines them into a single recording.

Every sample is stored at 16\,kHz as three aligned stems: the user's speech $s$, the rest of the scene $n$, and their mixture $x = s + n$. Counterfactual variants reuse the same rendered speech, room, and timing, and differ only in the label-relevant part of $n$. Descriptions are deliberately neutral: they state what can be heard but omit interpretive phrases, such as noting that a sound is loud enough to mask speech, so that the text conveys no more than the audio.

\subsection{Evaluation Metrics}
\label{sec:metrics}
 
We score only the actions a model takes. For each policy $k$, every
decision falls into one of the cases in Table~\ref{tab:scoring}. A
non-default prediction counts as correct only if it matches the reference level exactly. Summing over all samples gives, for policy $k$,
\begin{equation}
  P_k = \frac{\mathrm{TP}_k}{\mathrm{TP}_k + \mathrm{FP}_k}, \qquad
  R_k = \frac{\mathrm{TP}_k}{\mathrm{TP}_k + \mathrm{FN}_k}, \qquad
  F_k = \frac{2 P_k R_k}{P_k + R_k}.
\end{equation}
We report:
\begin{itemize}
  \item \textbf{F1} $= \frac{1}{K}\sum_k F_k$, the main metric, with \textbf{Recall} and \textbf{Precision} averaged over policies in the same way.
  \item \textbf{False Alarm Rate (FAR)}, the share of decisions with a default reference in which the model chose a non-default level, pooled over all policies.
\end{itemize}
\begin{table}[t]
  \centering
  \small
  \begin{tabular}{llc}
    \toprule
    Reference $y^*_k$ & Prediction $\hat{y}_k$ & Counted as \\
    \midrule
    default     & default                   & -- \\
    default     & non-default               & FP (false alarm) \\
    non-default & same level                & TP \\
    non-default & default                   & FN \\
    non-default & other non-default level   & FP + FN \\
    \bottomrule
  \end{tabular}
  \caption{Mapping policy-level predictions to true positives (TP), false positives (FP), and false negatives (FN).}
  \vspace{-6mm}
  \label{tab:scoring}
\end{table}

\section{Experiments}
\label{sec:experiments}

\subsection{Experimental Setup}
\label{sec:setup}

We evaluate seven LALMs that span commercial and open-weight systems at different scales: Gemini 3.8 Live, MiMo-V2.6-Flash, Qwen3-Omni-30B~\cite{xu2025qwen3omni}, Step-Audio-R1.1~\cite{stepaudio_r11}, Phi-4-Multimodal~\cite{abouelenin2025phi4mini}, Qwen2.5-Omni-7B~\cite{xu2025qwen25omni}, and Kimi-Audio-7B~\cite{kimiteam2025kimiaudio}. Gemini is accessed through its official API. Open-weight models with up to 30B parameters are served on four NVIDIA A30 GPUs, while MiMo-V2.6-Flash, with roughly 309B parameters, is served on Modal\footnote{\url{https://modal.com}}. All models receive the same system prompt, which describes the five policies and their levels, and return one level per policy. 

To examine how input modality and access to environmental context affect policy selection, we evaluate each model on the same samples under five input conditions:
\begin{itemize}
    \item \textbf{A: Full audio.} The model receives the complete mixture $x=s+n$, containing both the user's spoken request and the surrounding acoustic scene.
    \item \textbf{B: Background audio with text request.} The model receives the background stem $n$ without the user's speech, together with the request $q$ as text.
    \item \textbf{C: Speech audio with text scene.} The model receives the user's speech stem $s$, together with an oracle textual description of the surrounding acoustic scene.
    \item \textbf{D: All text.} The model receives both the request $q$ and the oracle scene description as text, with no audio input.
    \item \textbf{E: Speech only.} The model receives only the user's speech stem $s$, with no background audio or scene description.
\end{itemize}
All conditions use the same policy definitions and are scored against the original scene labels. Conditions C and D use the same scene descriptions, which state audible events without prescribing policy choices. Condition E serves as a request-only baseline for assessing how the addition of acoustic context changes the model's selections.

\begin{figure}
    \centering
    \includegraphics[width=\linewidth]{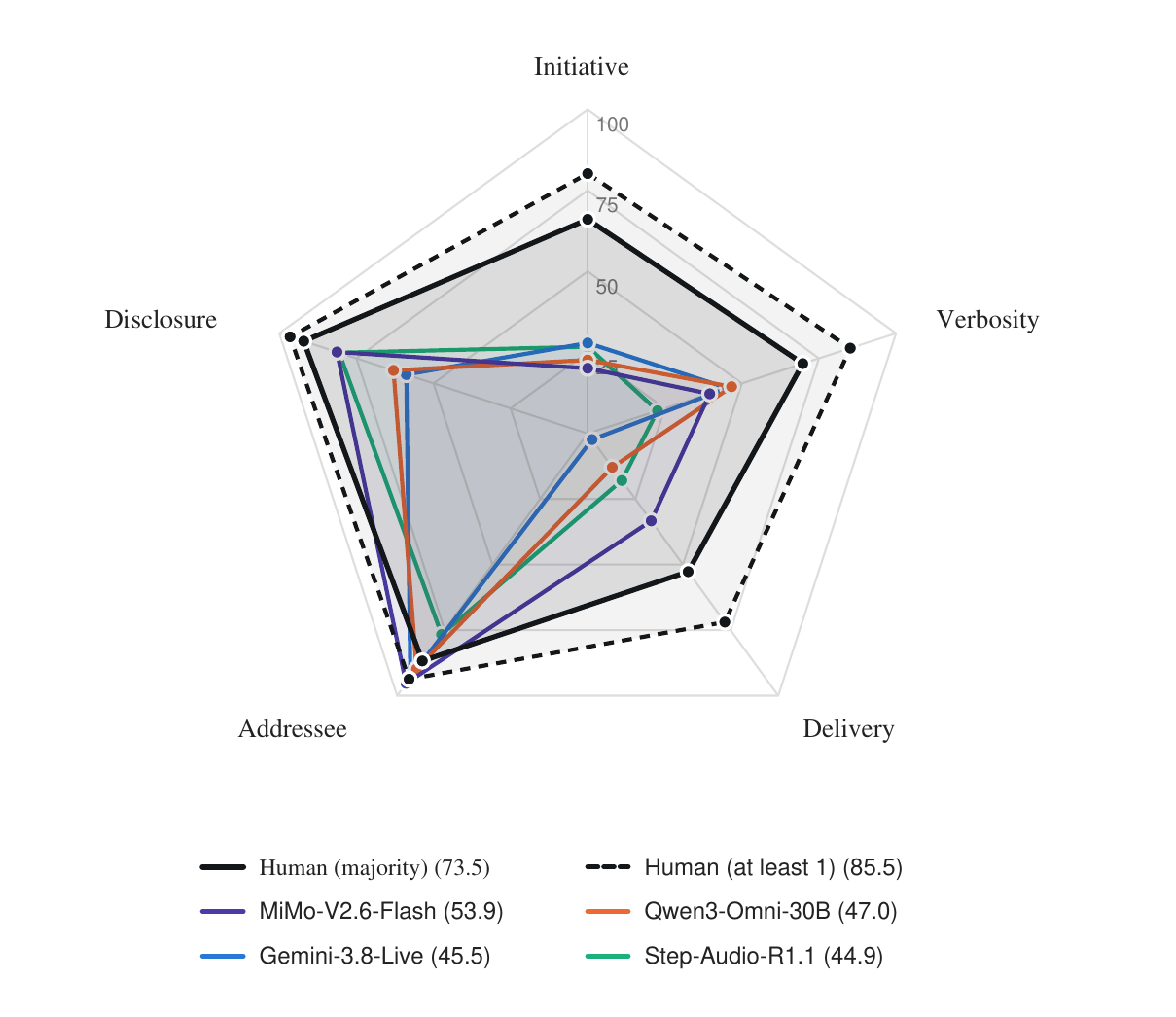}
    \caption{Comparison of per-policy F1 between human references and the 4 strongest models on the human-labelled subset.}
    \label{fig:per_policy_radar_chart}
\end{figure}
\begin{table*}[t]
  \centering
  \small
  \setlength{\tabcolsep}{5pt}
  \begin{tabular}{lcccccccccc}
    \toprule
    & & & \multicolumn{4}{c}{Human-labelled subset ($n=523$)} & \multicolumn{4}{c}{All ($n=2254$)} \\
    \cmidrule(lr){4-7} \cmidrule(lr){8-11}
    Model & Open Weights & Params & F1 $\uparrow$ & Recall $\uparrow$ & Precision $\uparrow$ & FAR $\downarrow$ & F1 $\uparrow$ & Recall $\uparrow$ & Precision $\uparrow$ & FAR $\downarrow$ \\
    \midrule
    Human (majority) & -- & -- & 73.5 & 75.3 & 73.0 & 5.0 & -- & -- & -- & -- \\
    Human (at least 1) & -- & -- & 85.5 & 85.7 & 85.7 & 2.4 & -- & -- & -- & -- \\
    \midrule
    MiMo-V2.6-Flash & \cmark & 309B (15B act.) & \textbf{53.9} & 47.4 & 69.1 & 3.6 & \textbf{55.6} & 48.6 & \textbf{70.9} & 2.9 \\
    Gemini-3.8-Live & \xmark & -- & 45.5 & 36.0 & \textbf{72.6} & \textbf{1.1} & 45.8 & 37.5 & 66.1 & \textbf{1.5} \\
    Qwen3-Omni-30B \cite{xu2025qwen3omni} & \cmark & 30B (3B act.) & 47.0 & 43.5 & 55.5 & 10.1 & 43.9 & 42.2 & 48.2 & 10.7 \\
    Step-Audio-R1.1 \cite{stepaudio_r11} & \cmark & 33B & 44.9 & \textbf{52.8} & 41.6 & 19.1 & 43.7 & \textbf{53.5} & 38.8 & 20.3 \\
    Phi-4-MM \cite{abouelenin2025phi4mini} & \cmark & 5.6B & 14.5 & 11.7 & 28.2 & 8.8 & 11.1 & 8.8 & 25.1 & 7.0 \\
    Qwen2.5-Omni-7B \cite{xu2025qwen25omni} & \cmark & 7B & 5.1 & 4.3 & 19.1 & 4.4 & 6.2 & 5.1 & 47.3 & 5.2 \\
    Kimi-Audio-7B \cite{kimiteam2025kimiaudio} & \cmark & 7B & 4.9 & 6.9 & 9.0 & 18.0 & 5.9 & 7.3 & 19.1 & 17.1 \\
    \bottomrule
  \end{tabular}
  \caption{Main results with audio input (A). F1: AAC-F1, the macro action F1 over five policies. FAR is false alarm rate, the share of policies whose label is the default where the system chose a non-default level. Human (majority): per policy, the level most annotators chose, with ties resolved conservatively. Human (at least 1): a policy counts as correct if at least one annotator agrees with the label, so it is an upper bound rather than a score. Best model is in bold.}
  \label{tab:main}
\end{table*}

\subsection{Results \& Discussion}
% needs: booktabs, pifont (\newcommand{\cmark}{\ding{51}} \newcommand{\xmark}{\ding{55}})

Table~\ref{tab:main} reports results under condition A. To check that the labels can be recovered from the audio, annotators chose, for each policy, the level they considered appropriate for the clip, and we score their answers against the label with the same AAC-F1 as the models. Each of the 523 labelled clips has one to three annotators (134 clips with one, 236 with two, and 153 with three). Because annotators sometimes disagree, we report two human references. \emph{Human (majority)} selects, for each policy, the level chosen by the majority of annotators. When no level receives a majority, we break the tie conservatively by choosing the annotation that results in the lower score. We use this reference for comparison with the models. \emph{Human (at least 1)} instead counts a policy as correct whenever at least one annotator selected the benchmark label; otherwise, it falls back to the majority annotation. Because this reference uses the benchmark label to select among annotator responses, it represents an optimistic upper bound rather than the performance of any individual annotator, and we therefore do not compare models against it. The gap between the two references (F1 85.5 vs.\ 73.5) reflects annotator disagreement. Both are reported only on the labelled subset.

On the human-labelled subset, humans (majority) reach an F1 of 73.5, while the best model, MiMo-V2.6-Flash, reaches 53.9. Over all 2{,}254 samples, MiMo leads with 55.6, followed by Gemini~3.8~Live (45.8), Qwen3-Omni (43.9), and Step-Audio-R1.1 (43.7). The three models under 10B do not exceed 11.1. The ranking of the leading model and of the three small models is consistent across both sets, but the three middle models swap order between them while lying within 3 points of each other, a margin we do
not treat as meaningful. When the strongest models act, they are nearly as precise as humans:
MiMo and Gemini reach a precision of 70.9 and 66.1 over all samples, against 73.0 for humans, and Gemini (72.6) is on par with humans on the labelled subset. Their recall, however, is 48.6 and 37.5, against 75.3 for humans: they act in only about half the cases that call for an action. Missed adjustments, rather than spurious ones, are the clearest difference between strong models and humans. Human performance does not reach 100, but this alone does not indicate
unsuitable labels. As Figure~\ref{fig:per_policy_radar_chart} shows, the human shortfall is concentrated in Delivery, which pulls the average down. Judging from audio
alone whether a scene calls for a quieter reply, or whether background noise is loud enough to warrant a louder one, is inherently ambiguous,
since perceived loudness depends on distance, room acoustics, and playback level. We therefore treat the human score as a practical reference for what can be inferred from the audio rather than as an
upper bound.

To delve deeper into the issue, we investigate whether these failures
stem from perception or from policy understanding. Comparing condition
A (full audio) with condition D (the same scene as text) in
Figure~\ref{fig:headline} divides the models into two groups. The three
models under 10B perform poorly in both conditions (D: 18.8, 10.0, and
15.9), so their failures arise before audio is involved: they do not
reliably understand or follow the policies. For the four larger
models, the text polygon encloses the audio polygon, coinciding only
where audio performance is already high, notably on Addressee. These
models therefore choose better when the scene is written out than
when they must hear it. Their text ceilings differ, however. MiMo and
Gemini reach about 80 in D (79.7 and 82.9), indicating that policy
understanding is not their main limitation, whereas Qwen3-Omni and
Step-Audio reach only about 60 (60.2 and 62.3), so both weaker
understanding and audio processing contribute to their errors. For
the strongest models, the drop from D to A thus reflects how the audio
is processed rather than an inability to follow the instructions.
Because D removes both the perception of the event and its integration
with the request, the following analyses separate these two stages.

\begin{table}[t]
\centering
\footnotesize
\setlength{\tabcolsep}{4.5pt}
\begin{tabular}{@{}l rrrrr@{}}
\toprule
\textbf{Model} & \textbf{A} & \textbf{B} & \textbf{C} & \textbf{D} & \textbf{E} \\
\midrule
MiMo-V2.6-Flash & \textbf{55.6} & \textbf{53.8} & 79.6 & 79.7 & 0.5 \\
Gemini-3.8-Live & 45.8 & 39.2 & \textbf{82.5} & \textbf{82.9} & 3.2 \\
Qwen3-Omni-30B \cite{xu2025qwen3omni}  & 43.9 & 34.6 & 55.3 & 60.2 & 8.7 \\
Step-Audio-R1.1 \cite{stepaudio_r11} & 43.7 & 37.8 & 62.7 & 62.3 & \textbf{16.4} \\
Phi-4-MM  \cite{abouelenin2025phi4mini}      & 11.1 & 12.3 & 17.5 & 18.8 & 4.3 \\
Qwen2.5-Omni-7B \cite{xu2025qwen25omni} & 6.2  & 6.4  & 9.8  & 10.0 & 0.0 \\
Kimi-Audio-7B   & 5.9  & 7.1  & 11.6 & 15.9 & 1.0 \\
\bottomrule
\end{tabular}
\caption{F1 under each input condition. A: full audio; B: audio without the user's speech, with the request as text; C: the user's speech as audio, with the scene as text; D: all text; E: the user's speech only, with no scene information.}
\vspace{-6mm}
\label{tab:conditions-results}
\end{table}

Perception is a second factor shaping the final result. To isolate it, we test whether each model can recognize the key sound event that should trigger a behavior change using a multiple-choice probe. Table~\ref{tab:recognition} compares recognition accuracy on the full mixture (user speech plus background) with background-only audio. For all models except MiMo, accuracy is lower on the full mixture, indicating that user speech masks relevant background events. This is consistent with SSEU-Bench~\cite{Yin2026sseubench}, which found that LALMs struggle to recognize sound events when speech and background audio overlap. However, correct recognition does not reliably translate into correct behavior: decision accuracy changes little depending on whether the key event is recognized.

Table~\ref{tab:conditions-results} further compares input conditions for the four larger models; models under 10B score low in every condition, making cross-condition differences less informative. Condition A uses the full audio, while B removes speech from the audio and provides the request as text. Surprisingly, every model performs worse under B than A (MiMo $-1.8$, Gemini $-6.6$, Qwen3-Omni $-9.3$, Step-Audio $-5.9$). Thus, although overlapping speech degrades event recognition, removing it does not improve downstream performance. Because B changes both the presence of the user's voice and the request modality, however, it does not isolate cleaner listening.

Condition C shows the opposite pattern: when the environment is described in text while the user's speech remains in audio, performance rises sharply ($+24.0$ for MiMo, $+36.7$ for Gemini, $+11.4$ for Qwen3-Omni, $+19.0$ for Step-Audio) and nearly matches the all-text condition D (79.6 vs.\ 79.7 for MiMo, 82.5 vs.\ 82.9 for Gemini, 62.7 vs.\ 62.3 for Step-Audio), with Qwen3-Omni retaining the only clear gap (55.3 vs.\ 60.2). These results suggest that hearing the user's request is not the limiting factor. Instead, the main bottleneck appears to be converting background audio into evidence for the decision, rather than recognizing the event alone.

\begin{table}[t]
\centering
\footnotesize
\setlength{\tabcolsep}{3.5pt}
\begin{tabular}{@{}l rr rrrr@{}}
\toprule
& \multicolumn{2}{c}{\textbf{Event Recognition (\%)}} & \multicolumn{4}{c}{\textbf{When recognized key event}} \\
\cmidrule(lr){2-3} \cmidrule(l){4-7}
\textbf{Model} & \textbf{w/o speech} & \textbf{Full} & \textbf{Clips} & \textbf{F1} & \textbf{P} & \textbf{R} \\
\midrule
MiMo-V2.6-Flash & 74.0 & \textbf{74.2} & 1325 & \textbf{58.3} & 69.8 & \textbf{53.4} \\
Gemini-3.8-Live & 63.8 & 38.6 & 690  & 57.5 & \textbf{70.6} & 51.8 \\
Qwen3-Omni-30B \cite{xu2025qwen3omni}  & \textbf{79.8} & 68.1 & 1217 & 41.4 & 50.6 & 40.6 \\
Step-Audio-R1.1 \cite{stepaudio_r11} & 73.4 & 46.9 & 839  & 42.4 & 41.7 & 50.0 \\
Phi-4-MM \cite{abouelenin2025phi4mini}       & 5.9  & 1.6  & 29   & 23.0 & 23.2 & 26.2 \\
Qwen2.5-Omni-7B \cite{xu2025qwen25omni} & 47.0 & 39.7 & 709  & 6.7  & 7.4  & 7.0  \\
Kimi-Audio-7B \cite{kimiteam2025kimiaudio}  & 25.7 & 12.5 & 223  & 5.7  & 11.4 & 7.9  \\
\bottomrule
\end{tabular}
\caption{Key-event recognition with and without user speech. Right: AAC performance under condition A on recognized clips. Bold indicates the best result per column.}
\vspace{-6mm}
\label{tab:recognition}
\end{table}

Table~\ref{tab:unwarranted} reports how often models change at least
one policy when none should. On the 798 all-default clips, rates under A
range from 10\% for Gemini and 13\% for MiMo to 62\% for Kimi-Audio and
69\% for Step-Audio, with Qwen3-Omni at 49\%. Under E, models rarely
change any policy (at most 9\%, except Kimi-Audio at 24\%), indicating
that most unwarranted actions are induced by the audio. Hard negatives
raise the rate for every model, from 17\% for Gemini to 79\% for
Step-Audio. The effect is strongly model-dependent: the two strongest
models are least affected, though even they react to about one in five
hard negatives.

\begin{table}[t]
  \centering
  \small
  \setlength{\tabcolsep}{4pt}
  \begin{tabular}{lcccc}
    \toprule
    & \multicolumn{3}{c}{All-default clips ($n=798$)} & Hard neg.\ ($n=150$) \\
    \cmidrule(lr){2-4} \cmidrule(lr){5-5}
    Model & A $\downarrow$ & E & $\Delta$ & A $\downarrow$ \\
    \midrule
    MiMo-V2.6-Flash  & 12.9 & 0.4 & +12.5 & 22.7 \\
    Gemini-3.8-Live  & \textbf{10.0} & 1.1 & +8.9 & \textbf{16.7} \\
    Qwen3-Omni-30B   & 49.4 & 1.9 & +47.5 & 70.0 \\
    Step-Audio-R1.1  & 69.0 & 9.3 & +59.8 & 79.3 \\
    Phi-4-MM         & 11.9 & 4.6 & +7.3 & 23.3 \\
    Qwen2.5-Omni-7B  & 30.1 & 0.0 & +30.1 & 62.0 \\
    Kimi-Audio-7B    & 62.2 & 23.9 & +38.2 & 70.7 \\
    \bottomrule
  \end{tabular}
  \caption{\textbf{Unwarranted actions:} share of all-default clips (\%) where the model still changes $\geq 1$ policy (lower is better). A: full audio scene; E: spoken request only; $\Delta = A - E$. Hard negatives contain a salient but irrelevant sound. \textbf{Bold:} lowest A.}
  \vspace{-6mm}
  \label{tab:unwarranted}
\end{table}

\section{Limitations}

Our benchmark has several limitations. All audio is synthesized using TTS and simulated acoustic environments, and scenarios are generated with LLM assistance. Although AAC-Bench includes both indoor and outdoor settings, it covers only a limited range of acoustic environments, so performance on in-the-wild recordings may differ.

Human annotations cover only 523 clips, with one to three annotators per clip, limiting reliable analysis of annotator disagreement across policies. Reference labels follow a prescriptive ``scene determines the label'' principle and assign a single level per policy, although multiple choices may be reasonable in practice.

Finally, the 2{,}254 samples come from 168 scenarios, creating correlations among variants. We do not report confidence intervals or repeated-run variance, so small model differences should be interpreted cautiously. Budget constraints also limited closed-source evaluation to Gemini 3.8 Live.

\section{Conclusion}

We introduced AAC-Bench, a benchmark for evaluating whether voice agents use surrounding acoustic context to select appropriate adjustments across five everyday interaction policies, with a diagnostic protocol that separates decision-making from response realization through aligned speech/background stems, matched audio--text conditions, and event-recognition probes. The two strongest models, MiMo-V2.6-Flash and Gemini 3.8 Live, perform substantially better when scenes are described in text, with relative AAC-F1 reductions of 30\% and 45\% under full audio. Errors are dominated by missed adjustments, though unwarranted actions persist on hard negatives. Oracle background descriptions recover much of this loss, while providing the request as text alongside background audio does not. Correct event recognition also does not guarantee correct policy selection. Overall, the results point to a bottleneck in using background-audio evidence for decision-making, with perception, salience, and integration still partly entangled. We hope AAC-Bench supports voice agents that better decide both when to adapt and when to leave behavior unchanged.

\section{AI Assistance Disclosure}

Generative AI tools were used to assist with code development and debugging, figure preparation, and writing and editing of the manuscript. Specifically, we used Claude Code and Claude (Claude Opus 5.5), as well as ChatGPT (GPT-5.6 Sol and GPT-6 Astra). All AI-assisted outputs, including code, figures, analyses, and text, were reviewed, verified, and revised by the authors. The authors remain fully responsible for the methodology, experimental results, interpretations, and final content of the paper.
%%% The acknowledgments section is defined using the "acks" environment
%%% (rather than an unnumbered section). The use of this environment 
%%% ensures the proper identification of the section in the article 
%%% metadata as well as the consistent spelling of the heading.
% needs: booktabs, pifont (\newcommand{\cmark}{\ding{51}} \newcommand{\xmark}{\ding{55}})

\begin{acks}
This research is funded by Vietnam National
University HoChiMinh City (VNU-HCM) under grant number: C2026-20-28

We acknowledge Ho Chi Minh City University of Technology (HCMUT), VNU-HCM for supporting this study.

\end{acks}

%%%%%%%%%%%%%%%%%%%%%%%%%%%%%%%%%%%%%%%%%%%%%%%%%%%%%%%%%%%%%%%%%%%%%%%%

%%% The next two lines define, first, the bibliography style to be 
%%% applied, and, second, the bibliography file to be used.
% \newpage
\bibliographystyle{ACM-Reference-Format} 
\bibliography{sample}

%%%%%%%%%%%%%%%%%%%%%%%%%%%%%%%%%%%%%%%%%%%%%%%%%%%%%%%%%%%%%%%%%%%%%%%%

\end{document}